# A Multi-Agent Method for Detecting and Verifying Technical Flaws and Departures from Codal Intent in Building Codes

M.Z. Naser, PhD, PE
School of Civil and Environmental Engineering & Earth Sciences, Clemson University, USA
Artificial Intelligence Research Institute for Science and Engineering, Clemson University, USA
E-mail: mznaser@clemson.edu, Website: www.mznaser.com

## Abstract

Building codes and standards express design requirements through clauses, tables, figures and equations that engineers are expected to apply as written. This expectation rests on each provision agreeing with the rest of the document, whereas in practice, conflicts between provisions range from typographical errors to technically wrong requirements that lead to unconservative designs. Although errata correct the conflicts users report, the actual share of conflicts that remain unreported has not been examined, leaving the number and severity of such conflicts in current standards unknown. To bridge this gap, we develop a multi-agent procedure in which artificial intelligence (AI) agents audit a building code for conflicts between its provisions. The conflicts reported by these agents are then examined by a separate set of adversarial agents that seek to refute each one, with planted false claims serving as controls. The conflicts that survive this step can then be judged by practicing engineers who are blind to the agents' verdicts. We apply the procedure to seven building codes and standards from five publishers in three jurisdictions. Our findings indicate that all seven documents contain some flaws, and that five practicing engineers judged 82% of the 292 items reported by the agents as real (by majority vote). We also note that 112 of these items passed blind verification, of which 39 are critical (24 lead to unconservative designs), and 73 are of high consequence. These results indicate that conflicts capable of altering a design persist in current standards across jurisdictions, and that a systematic audit by AI agents can complement the committee and public review that precedes each edition.

## 1. Introduction

In 1966, Fenves [1] showed that the provisions of a structural design specification could be written as decision tables. Once written in this form, the provisions could be mechanically checked for completeness and the uniqueness of the actions they prescribe. The property for which these tables were tested is the internal consistency of a code, namely, the condition that the references, symbols, tables and figures a clause invokes exist and mean what the clause needs. Further, consistency also requires that all routes a document offers to one quantity return the same value. Engineers who apply a code act on this property under two assumptions: 1) that a clause can be executed as printed, with the cited clauses, table rows and symbol definitions present and pointing to the intended content; and 2) that where a document gives two routes to the same quantity (e.g., an equation and a table, a clause and a figure, a body clause and its commentary), the two agree within the stated precision.

The above implies that internal consistency is a property of pairs of statements within a single document. This means that checking such a consistency requires searching all pairs that refer to the same object. Such a search is difficult to perform by hand for modern building codes or standards. These documents run to hundreds of pages; the two sides of a disagreement are often many pages apart, and much of the content that governs a result sits in tables, charts, and typeset equations that plain-text extraction does not preserve. Successive codal editions are often revised clause by clause by different task/committee groups. Since an amendment can change one side of a pair without the other, a statement about the consistency of a document requires a check that covers the whole document (and possibly across documents) after a revision, as opposed to a review of the clauses that were edited.

Once published, publishers correct inconsistencies through errata and corrigenda [2]. Such corrections depend on an engineer noticing a discrepancy and reporting it. Generally, they list the errors users have found and say little about those that remain. More recently, automated code checking has a long history, spanning from the Standards Analysis, Synthesis and Expression (SASE) framework [3,4] to rule engines for building models [5,6] to natural language processing that extracts rules from regulatory text [7,8]. These systems translate provisions into executable rules to check a design against them, and the translation step assumes that the provisions themselves are consistent. In practice, design offices, as well as software developers who encode provisions into analysis programs, and national bodies that adopt or adapt a model code all inherit whatever a standard prints. Now, if one takes the case of a cross-reference that points to the wrong clause in a code adopted in several countries, bodies that adopt the code and software developers then resolve the same ambiguity independently, and they need not resolve it the same way.

From the above, one may infer the following question: can the internal consistency of a building code or standard be checked across the entire document, including its tables, figures and equations, at a cost a committee can bear? Can such a check report findings whose reliability is measured, as opposed to asserted? It also remains unclear if a method of this kind transfers across publishers, countries and document types. This can be paired with a further uncertainty about which classes of inconsistency are frequent enough and consequential enough to justify a check before publication. Answering these questions calls for a procedure that reads the document as an engineer would, including page images, and separates the identification of a candidate error from its verification.

From this lens, we develop a layered procedure in which artificial intelligence (AI) agents built on large language models (LLMs) audit a code/standard for internal inconsistencies and a separate set of agents, blind to the audit, attempts to refute each finding against the page images before sharing their findings with human reviewers or committee members. The procedure itself is defined independently of any model, so that it can run on commercial models or on local (open-source) models hosted by the organization/committee that owns the documents. We then place the procedure against structural and fire codes and standards from several publishers and jurisdictions, with practicing engineers adjudicating findings.

## 2. Background and related work

This section briefly reviews how standards are revised and corrected and what existing computational approaches check.

### *2.1 How standards are developed, revised and corrected*

Building codes and standards are produced by consensus committees whose procedures are set by accreditation rules [9,10]. In the United States, standards developers accredited under the essential requirements of the American National Standards Institute (ANSI) revise documents through balloting, public comment and resolution of negative votes, and a standard is reaffirmed, revised or withdrawn on a fixed cycle [9]. European standards follow the internal regulations of the European Committee for Standardization (CEN) and the European Committee for Electrotechnical

Standardization (CENELEC), in which technical committees prepare drafts, national bodies vote, and corrections are issued as corrigenda, which are later incorporated into consolidated versions [10].

Historically, practitioners have criticized poorly worded or ambiguous code provisions [11,12], and recent reviews of code development describe codes that grow in length and complexity with each cycle [13,14]. These processes revise documents clause by clause, wherein the task group responsible for one chapter can change a limit, renumber a table or move a provision to an annex, and the clauses elsewhere that cite the old content are revised when someone finds them. It is worth noting that the documents in this setting are often long and densely cross-referenced. For illustrative purposes, the documents examined in this study and described in a later section contain over 3,000 internal cross-references across more than 700 pages (i.e., a rate close to 4.2 per page).

It is typical for professional organizations to maintain lists of corrections to published standards (see [2] for an example from outside the set examined herein). These corrections often depend on reports from engineers or committees and arrive after publication and are distributed separately from the copies users already hold. The magnitude of this problem grows when one knows that several national codes are adopted from or patterned on a small number of model documents. Therefore, any inconsistency in a model document propagates to each document that copies it, and a correction issued to the model document does not automatically reach its copies.

## *2.2 Computational approaches and the remaining gap*

As noted earlier, computational treatment of codes began with representing provisions as decision tables [1]. Since then, this has evolved into the SASE (Standards Analysis, Synthesis, and Expression) framework, which modeled a standard as a network of provisions and data items to check completeness and redundancy [3,4]. Later work on automated compliance checking built rule engines for building information models (BIMs) [5,6] and used semantic natural language processing (NLP) to extract rules from regulatory text with high precision on selected chapters [7,8]. More recent studies apply pretrained LLMs to regulatory text for compliance checking and for transforming code text into checkable rules [15–18]. Studies in structural and fire engineering have also evaluated such models on licensure examination questions and steel design tasks [19–21].

LLMs have been shown to read text and page images together, placing checks on tables, charts and equations within reach of an automated reader [22,23]. They can also generate fluent but false statements (i.e., hallucinations), and the rate at which they do so depends on the task and context [24,25]. At this point, long inputs seem to strain these models, and they tend to use information placed in the middle of a long context less reliably than information near the ends [25]. To overcome such a limitation, agent frameworks that interleave reasoning with tool calls allow a model to open selected pages, render them and run scripts, rather than holding an entire document in a single context [26]. There have also been several works in the evaluation literature that have developed safeguards against false statements, including agreement between independent model judges [27], sampling and voting across repeated runs [28], and debate between agents [29]. It has also been shown that a model asked to check its own output often fails to correct it [30] and may favor text it produced [31]. On a separate front, crowdsourcing seems to provide an additional safeguard for planted gold items, whose correct answers are known in advance, and is used to detect inattentive or unreliable workers [32]. As one can see, the components needed for a check of internal consistency exist in separate literatures, and the evaluation work tests them on benchmark tasks with known answers as opposed to bodies of knowledge (e.g., building codes or standards).

## 3. Methods

Here, we detail the procedure, the taxonomy used to program its findings, and the proposed framework for validating them.

### *3.1 Design principles and model independence*

The procedure developed in this study examines the internal consistency of a building code or standard. For this purpose, the procedure compares statements within a document and does not assess whether a provision is technically correct. Statements from a second document are included in this comparison only when the audited document adopts them as part of its own content, as in the case of amendments and corrigenda. These corrections change the text of the document that they correct. Thus, the procedure reads the two together via a comparison that is carried out by AI agents, which allows the whole document to be checked after a revision.

The agents in this procedure are instances of a LLM that are given a task description, access to a restricted set of files and tools, and a fixed output format [26]. Each agent receives text extracted from a PDF file, rendered page images and clipped regions, and a short task specification, and returns its results as rows in a table with a fixed schema. These agents serve in two roles, in which *audit* agents search the document for candidate inconsistencies and *verification* agents, blind to the audit, try to refute these candidates. As the agents interact with the procedure through these inputs and the fixed schema of their output, any model that accepts text and images and follows a structured output format can be substituted in either role. Such models include commercial models accessed through an application programming interface (API) and/or open-weight models that can be run locally. The latter option is of practical interest to this study, as well as standards bodies, whose draft documents may be subject to terms that restrict sending them to an external service. The same interface also allows models of different sizes to share the audit, with mechanical checks assigned to smaller models and the comparison of rendered tables and figures assigned to larger ones.

Regardless of the model assigned to each role, the findings that pass from audit to verification must be traceable and reproducible. We consider a finding located when it cites the clause, the printed page label and the PDF page on which both sides of the disagreement appear, quotes both sides, and names the rendered page image on which they were read. The page labels need particular care in standards, where printed and file page numbers differ by an offset that changes across the front matter, annexes and commentary. Therefore, the procedure builds a page map per document and does not assume a constant offset. Once a finding is located in this way, a verifier can check both sides on the printed page without relying on the agent that raised it. For this purpose, the document is the one input that the audit and verification agents share, which prevents a verifier from being persuaded by the reasoning of the agent that raised the finding. Further, the procedure reports the full outcome of the verification, including withdrawn and downgraded items, along with the verifiers' votes.

The audit and verification agents in this study were run on open-weight models hosted on local hardware. Two models from one developer were used, referred to hereafter as Agent A and Agent B. The model names are not reported in this paper, as the goal of this paper and its findings do not rest on the output of either model alone (i.e., the focus of this study is on the method itself as opposed to the performance of the agents. A systematic examination into agent/provider combinations will be conducted in a future work). Each finding is first checked against the printed page by verifiers that face planted controls, and then by engineers who are blind to the verdicts. Figure 1 shows how these principles are arranged in a workflow of five layers, namely, setup, audit, synthesis and blind verification, followed by external validation. To keep the findings reproducible, the phases write their outputs to a run directory to which files are added (and are not allowed to be overwritten). Thus, when the procedure is rerun on the same document, the new run receives its own directory and compares its findings with those of earlier runs on the same file, which is identified by a cryptographic hash.

It should be noted that we do not name the audited documents in this paper. This practice follows coordinated disclosure, which is common in security research and in other fields where a published flaw can cause harm before it is corrected [33–35]. Under this practice, a flaw is first reported to the party that maintains the affected system, and its details are published after that party has had the opportunity to correct it [34]. The construction sector has already adopted security frameworks from other fields [36], and the same reasoning applies to codes and standards. Several of the findings reported herein are unconservative, and the documents containing them are in use during design. Therefore, the findings are communicated to the committee responsible for each document, and this paper reports the procedure, along with the types and rates of conflict across the set. The purpose of this study is to support the committees responsible for maintaining and modernizing these documents.

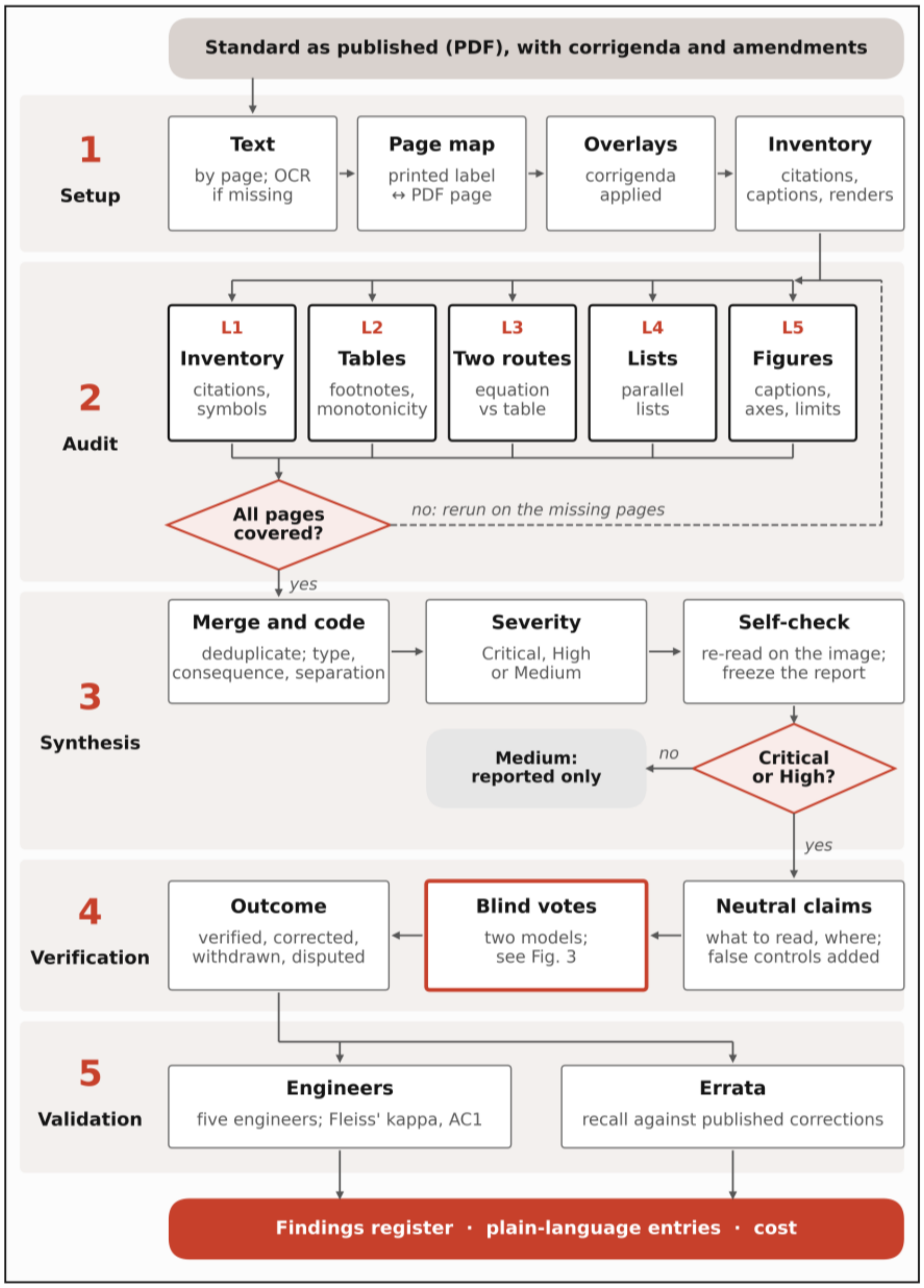

Fig. 1 Workflow of the audit procedure

## *3.2 Setup*

Setup prepares the document so that agents read the same evidence an engineer would. More specifically, the text is extracted page by page with page markers, and pages whose text layer is missing or nearly empty are processed with optical character recognition and marked as low confidence. The page map stores the printed labels for the PDF pages and flags any offset changes that arise. When a document set contains a base document and its corrigenda or amendments, the corrections are attached to the base document as overlays. Codal clauses amended in a corrigendum are then applied in their corrected form.

The setup phase also counts the denominators that later normalize the findings. For example, scripted extraction places the captions, clause headings, annex headings and citations in an inventory, which gives the number of internal cross-references, tables, figures, equations and clause headings in the document. These counts allow rates of inconsistency to be stated per opportunity (e.g., per 100 cross-references, per 100 table cells) as well as per page, which allows documents of different density to be compared.

### *3.3 Audit layers*

As shown in Fig. 1, the audit consists of five layers, each running as a separate agent per document and designed around distinct ways a document can disagree with itself. The first layer, the inventory layer, checks the document's internal citations against the inventory built during setup. This check is largely scripted and reports references to clauses, tables, figures or equations that do not exist in the document. The same layer also flags symbols used without definitions and unbalanced brackets in equations. However, text extraction often garbles typeset equations, and some of these flags arise from errors in the extracted text. Therefore, the flags are kept as candidates, and a candidate becomes a finding once a later layer confirms it on a rendered image of the equation.

Rendered images are also the basis of the second layer, which examines tables on clipped regions of the page rendered at 300 dpi. This layer's agent first checks the footnote marks in the cells against the footnotes printed under the table, in both directions. It then checks that the basis stated in a footnote matches the table title. Where a table repeats a block of values, the duplicate blocks are compared cell by cell, and where a table divides a range into bands, the band limits are checked for gaps and overlaps. Some tables also follow a trend implied by the clause that defines them, such as increasing one parameter to improve a predefined performance (e.g., sectional capacity) fire rating. For these tables, the agent transcribes the table into a file and tests monotonicity using a programming script that detects a single misplaced value without relying on visual inspection.

Scripts also perform most of the numerical checks in the third layer, which examines the routes a document may offer for the same quantity. Where both routes are given, the agent computes both. For instance, when a table is said to be generated by an equation, the agent back-solves the table's inputs in an independent script and compares the equation with the table. If most values are reproduced to within a rounding margin, the values that are not reproduced are reported with corrected values. Similarly, charts are compared with their equations in the same manner. For this purpose, the curve coordinates are extracted from the vector paths of the PDF file where such paths exist. Where they do not, the chart is digitized, and the reading error is stated with the finding. The same layer compares body clauses with annexes, commentary and amendments, as well as the scope and validity statements of the methods that a document offers.

Further, codes/standards often repeat a list of conditions or requirements. So, the fourth layer searches for such parallel lists. Each enumerated block is given a fingerprint from its item count and the opening words of its items. Blocks with similar fingerprints are then paired, and the pairs are compared word by word. The agent then reviews the differences for changed connectives (and, or, nor), section numbers, limits and units that the surrounding text does not explain.

Figures and tables provide a practical means of applying a codal provision in practice. Therefore, checks confined to the running text miss a large part of what users rely on, and the fifth layer examines the figures on rendered page images. Herein, the agent checks the figure caption against the curves it describes and the legend against the terminology of the governing clause. It also compares the axis ranges with the scope stated in the clause, the intercepts and limits with the tables, and the annotations with the clause that governs them.

### *3.4 Taxonomy of inconsistencies*

The findings from these layers are first coded by the type of flaw or inconsistency, using eight classes defined by where the two sides of the disagreement appear in the document. The simplest class is the *cross-reference* error, in which a cited clause, table, figure or equation does not exist or covers something else. *Definition and symbol* errors are related to these and include symbols used without definition, symbols defined twice with different meanings, and definitions that point to the wrong clause. *Table-internal* errors are confined to one table and include footnote marks without footnotes, footnotes that state a basis different from the table title, values that break the trend the clause implies, and duplicate blocks that differ. *Equation vs. table* or *figure* errors arise where an equation and the table or chart it is said to generate give different values. Figures can also disagree with the text, and figure vs. clause errors arise when a figure shows a range, limit or label that the governing clause contradicts. *Parallel text* errors arise where two lists or clauses that should match differ in a connective, a limit or a reference. Then, *scope and applicability* errors arise in a similar way across the parts of a document, where the body, an annex, the commentary or an amendment state different conditions of validity for one method. Finally, *units and notation* errors include incorrect conversions between unit systems and constants paired with the wrong unit.

The second code describes the nature of the inconsistency, which is *editorial*, *logical* or *numerical*. Editorial inconsistencies are slips in wording or numbers whose intended meaning can be recovered from the context, whereas logical inconsistencies are pairs of statements that cannot both hold. On the other hand, numerical inconsistencies are pairs of quantities that disagree by a measurable amount. The consequence code then states if a clause can be executed as printed. When a computed quantity changes, the same code calculates the percentage difference between the two routes and indicates its direction (conservative, unconservative or unknown). The location of the two sides is also coded through their separation, which is the number of pages between them, together with a note if they appear in different parts of the document (body, annex, commentary or amendment). The outcome of verification (to be discussed in Section 3.6) completes the code.

Take the following examples from the documents audited in Section 4, which show how these classes appear in practice. Each example is described by its type and size. In one case, an equation cites a figure that does not exist in the document. This citation is a cross-reference error, leaving a step in the calculation without its source. In a second case, two lists in one clause that should match differ in their members. The difference between the two lists is a parallel text error.

Similar issues can be seen in another document, where a note to a figure provides one pair of values for a factor in an equation, while the commentary for the same equation gives a second pair that is about an order of magnitude smaller. The figure values are printed on a different unit basis from the accompanying equation (though this explanation is not provided in this document). Thus, a result computed from the figure is overstated severalfold (see Fig. 2). Units also appear in one portion of the document under examination, where a dimension is converted between unit systems to a value that differs by more than 10% from the value obtained from the conversion basis printed in the adjacent commentary table. In another document, the footnotes to several tables state a material property that is more than 10% higher than the largest value in the property table of the same document. Therefore, the tables and the equations that the same chapter offers for the same purpose are based on different material properties.

As one can see from these examples, many of the consequential inconsistencies appear in tables, figures, equations and notes, as opposed to the running text. Table footnotes, figure annotations, where-lists under equations and unit conversions in the commentary are short and are often edited separately from the clause that uses them. Such content is easily missed by a reviewer reading the clause, and it is also poorly preserved during text extraction. Typeset equations lose their structure, table cells lose their alignment, and chart curves are not text at all. This means that a check confined to extracted text would miss these classes or report false inconsistencies caused by the garbled extraction. For this reason, the requirement of Section 3.1 that a finding name the rendered image on which it was read applies to all findings about tables, figures and equations, and a finding that omits the image is void.

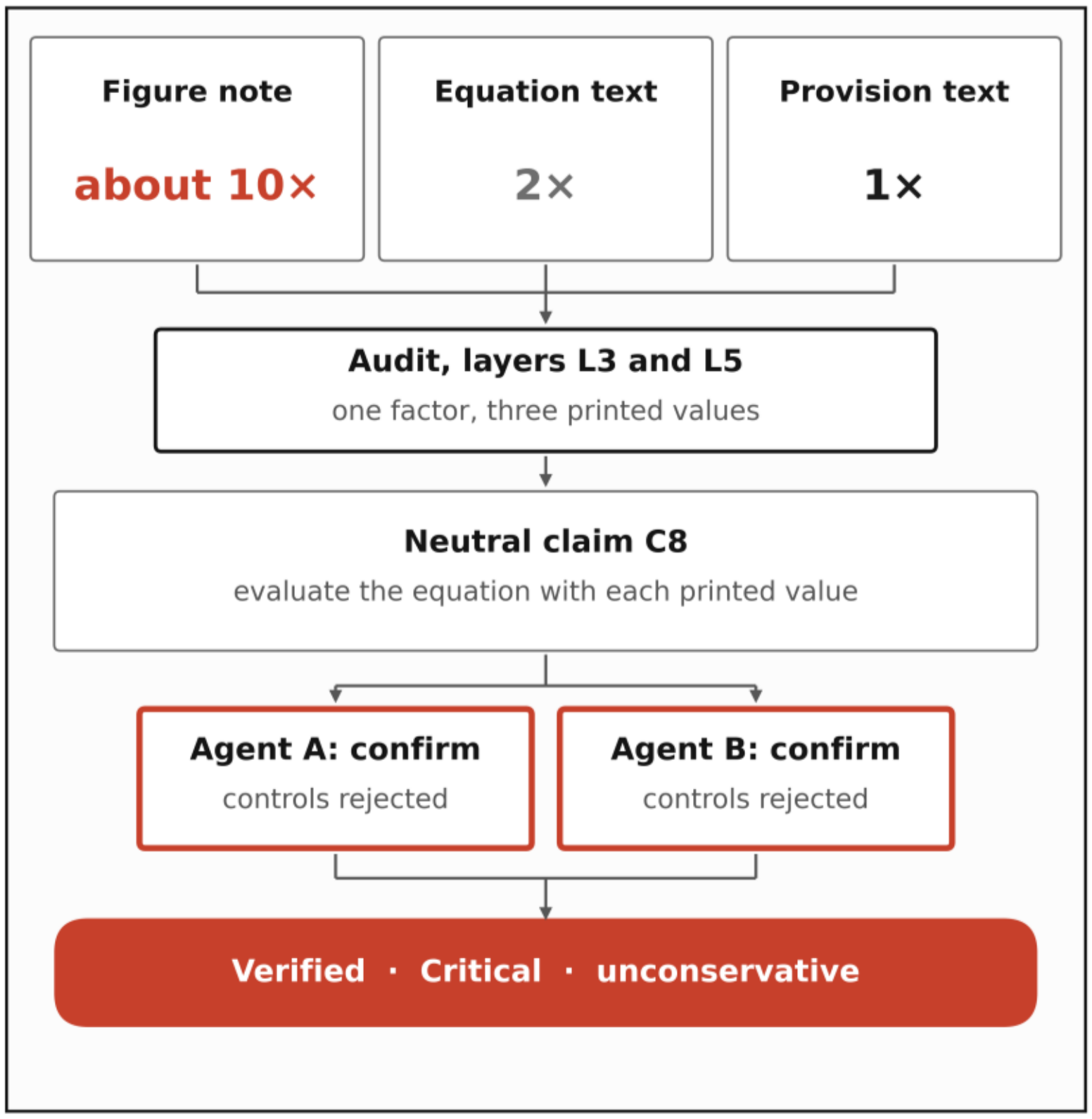

Fig. 2 Worked example of an inconsistency between a figure note and the commentary in one of the audited documents

### *3.5 Severity*

We define severity so that it reflects the consequences for an engineer who applies the document as printed, and a finding takes the highest tier for which it passes a test. In particular, findings are *Critical* when following the document as printed yields a numerical result or a pass-or-fail decision that differs from another route or statement in the same document, and the difference is unconservative or at least 10%. Then, findings are *High* when a clause cannot be executed as printed (an undefined symbol, a missing cited table or clause, a contradictory scope), or when the two routes differ in the conservative direction by less than 10%. Findings can also be labeled as *Medium* when the results a user would compute are unchanged, such as a typographical slip or a difference within the printed precision. Any numerical difference larger than the stated rounding tolerance is at least High. In this study, Critical and High findings were used in the blind verification, and Medium findings are reported separately to minimize token usage and computational overhead.

### *3.6 Blind verification*

The verification agents introduced in Section 3.1, hereafter verifiers, receive each finding in a form that allows them to refute it but not confirm it. For this purpose, each finding is rewritten as a neutral claim that states what to read and where, such as "Read Table X row 3 on p. N and Table Y row 3 on p. N+1; report both values and any clause that reconciles them". The claim omits the severity of the finding, the reasoning of the agent that raised it, and any statement that a disagreement exists. Where a claim rests on a calculation, it gives the formula, the inputs with their source clauses and pages, and the stated result, which the verifier recomputes. The claims are then numbered in page order and grouped into files of at most nine claims.

These claim files also contain control claims, which check that a verifier reads the cited page and does not simply confirm the claims it receives. The controls are written in the same format as the real claims but are incorrect on the page, for example, a wrong cell value, a swapped pair of values, or a table title with the wrong member type. Two controls are placed at random positions in each first-round file, and one or two in each second-round file [32]. The list of controls is stored out of the verifiers' reach. The same separation applies to the files that a verifier can open. Verifiers work in a staging folder that contains the claims file, the extracted text, the PDF file and pre-rendered images of the cited pages and clips, and they end their reports with a list of the files they opened.

Once launched, the verifier is instructed to try to refute the claims in the primary source and to return one comment per claim. The comment gives a verdict (confirmed, partly confirmed with the part named, refuted, or unable), an exact quotation with its page number, and the name of the image viewed for any table, figure, or equation. For completeness, votes only count as valid when their quotation is found in the document text.

Figure 3 shows how these votes are combined over the rounds of verification [27,28]. The first round assigns one verifier from each of two distinct models to a claims file. Then, claims confirmed by all valid votes from both models are verified, and all other claims advance to a second round, in which two additional verifiers per model read them. It is also possible for some claims to return with partial votes that are verified with corrections when at least two verifiers provide compatible corrections, or when the correction is confirmed on the image, and the corrections are listed with the original wording.

Claims with a refuting vote go to adversarial resolution, in which the evidence of the refuting verifier is read on the image. If the evidence holds, the claim is withdrawn or downgraded. If it does not, two tie-breaking verifiers receive the claim together with two unattributed passages. The claim is kept if both parties confirm it; otherwise, it is reported as disputed, with both sides quoted. Verifiers may also raise new findings of their own, and these findings trigger at most one further wave of verification. Findings raised after that wave are listed as unverified.

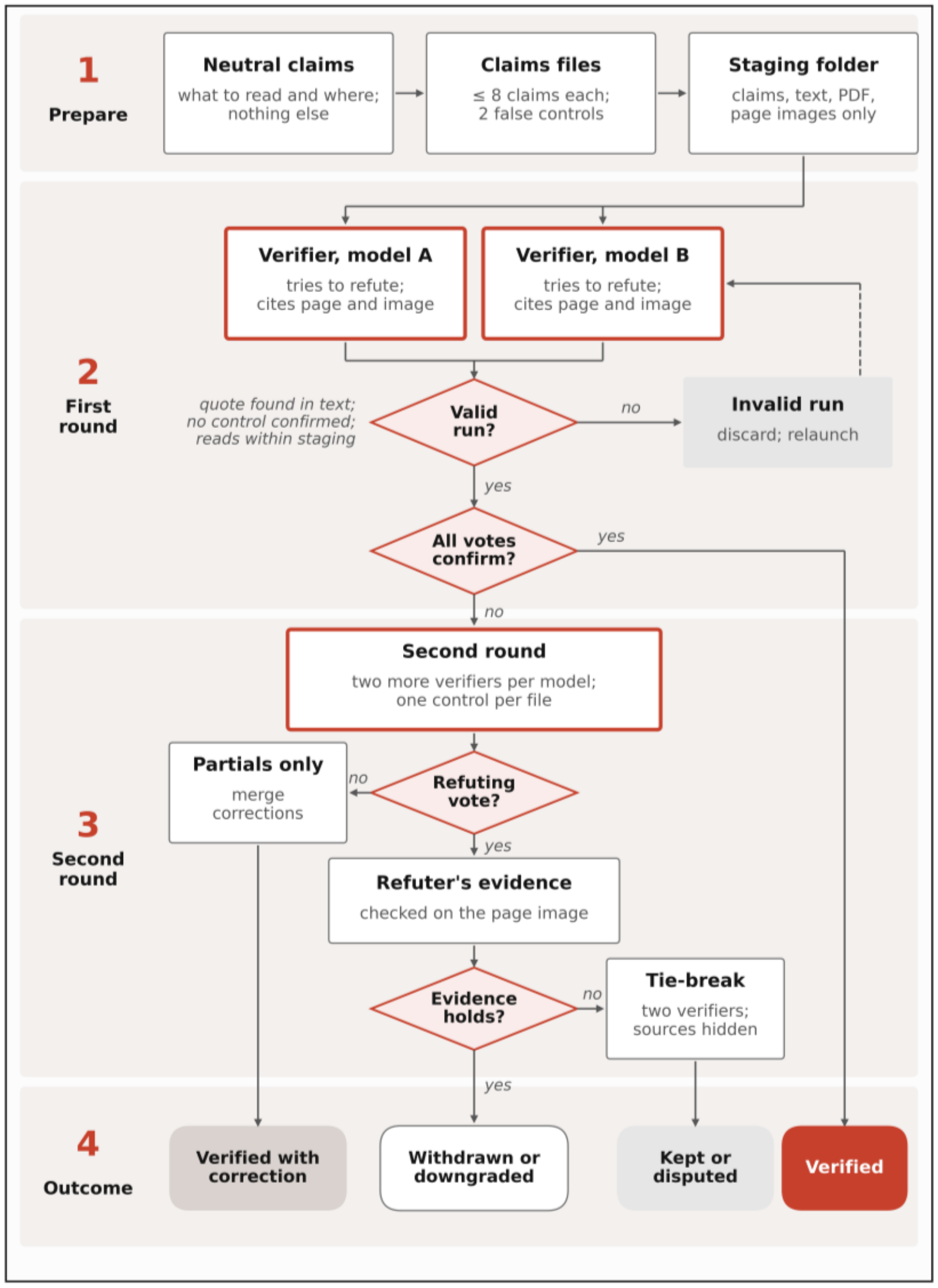

Fig. 3 Blind verification protocol

### *3.7 Validation framework*

The described tally measures agreement between agents, and agreement between agents from a common lineage may reflect shared errors. Therefore, the procedure adopts two additional and external checks.

The first is adjudication by practicing engineers, where a predefined number of engineers (selected as five herein) receive, separately, a workbook in which the items are listed under shuffled identifiers, each with its document, clause, printed and PDF page, the plain statement of the finding, the pages to open, and a one-line instruction for checking it. The engineers can study the material and then mark each item as real, not real or unsure and, if real, its severity. The workbook intentionally mixes verified Critical and High items with Medium items, figure items, verifiers' side findings, and unverified remarks, so that the engineers cannot infer an item's status from its presence alone. The key that links shuffled identifiers to outcomes is held separately. Items are judged real when the majority of engineers (i.e., at least three of the five herein) answer real, and precision is the share of verified items judged real in this way. We measure agreement among the engineers using Fleiss' kappa [37], an extension of Cohen's kappa [38] to multiple raters, and Gwet's AC1 [39]. The latter is reported because kappa approaches zero when nearly all answers fall into one category, even when the engineers agree on most items [39]. First answers are reported without reconciliation.

The second check is recall against published errata. Where a publisher has issued corrections to the audited edition, the corrections are classified as internal inconsistencies or technical changes, and the share of the former that the audit recovers is a measure of recall against an external standard. This check depends on the existence of errata for the exact edition audited.

### *3.8 Outputs and cost accounting*

The procedure writes a report per run that includes the pre-verification findings, the verification tally with the votes and their model identifiers and a table of withdrawn, downgraded and disputed items. It also writes a plain-language entry for the verified findings (location, what the two sides say, how to check it in one line, and what a user would get wrong). The same phase assembles the blind adjudication workbook of Section 3.7. Cost is recorded as the tokens consumed by the agents, by phase and by document, so that the cost of the procedure can be stated per 100 pages.

## 4. Analysis and results

This section presents the results of applying the procedure to seven building codes and standards.

### *4.1 Documents*

The seven documents used in this study were chosen to span publishers, jurisdictions, document types, editions, and sizes. The documents are referred to in this paper by the labels D1 to D7. The set includes documents on structural design. Together, these documents cover five publishers across three jurisdictions, totaling 700 pages. The documents were audited across the editions and printings held, with the published corrections incorporated in the copies themselves. Please note that some of the editions have since been superseded, and their findings are reported for the audited editions. The inventory counts of the set serve as denominators, and overall, the seven documents contain more than 3,000 internal cross-references, 100 tables, 200 figures and 320 numbered equations. Density varies widely across the set, and the number of internal cross-references per page differs by a factor of about three between documents.

### *4.2 Verification outcomes*

Verification used two models, with 78 verifier launches across the first round, the second round and the side waves. All 132 votes on control claims caught the planted error (with one partly confirmed), and the file shows that the verifiers reported staying within their staging folders. Of the 112 findings that were identified in the verification or were raised and verified in the side waves, 92 were verified as worded, and 20 were verified with a correction. There were no findings that were disputed, withdrawn or left under-verified (see Fig. 4).

The corrections were concentrated in D1, D2 and D3 (11 corrections among 18 findings), compared with 9 corrections among the 94 findings of the other four documents. The corrections were refinements as opposed to reversals. Typical corrections narrowed a page range, named a second location where the same value appears, or restated what a note prints as distinct from what it points to. That said, there was one vote that refuted a real claim. On inspection, the refuting verifier quoted the same passage as the other verifiers of the claim, and its verdict described the document's citation (to a figure that does not exist) as refuted, as opposed to the claim that the citation is wrong. Therefore, the claim was retained with its correction. The results displayed in Fig. 4 measure agreement among model verifiers on claims they could check against the page, and they do not, by themselves, establish precision. As mentioned earlier, it is possible that findings confirmed by all verifiers can still be wrong in a way that both agents share. To examine this possibility, precision against human judgment is reported in Section 4.3.

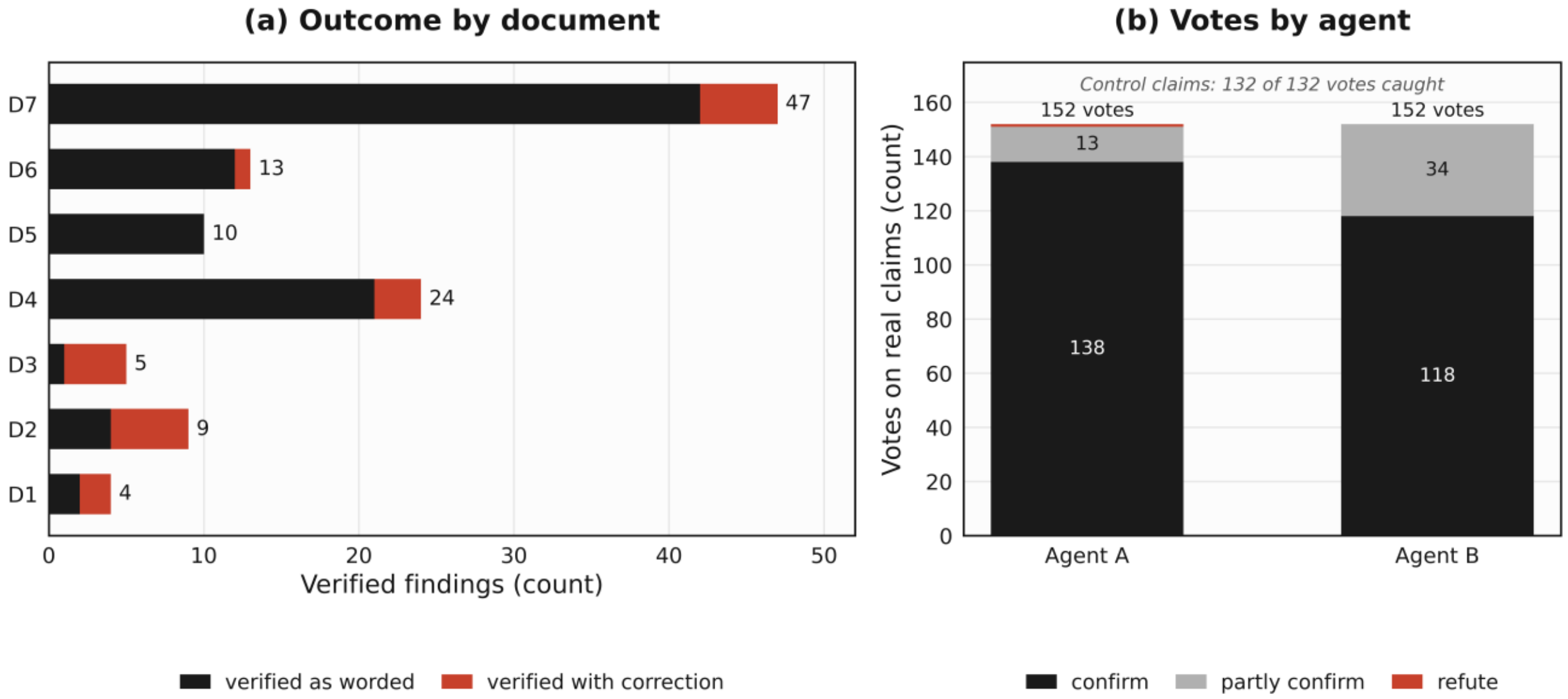

Fig. 4 Verification outcomes by document and votes by model

## *4.3 Adjudication by engineers*

Five practicing engineers independently judged the 292 rows of the blind workbook over 4.8 to 6 hours each (see Fig. 5). Of the 112 verified findings, the engineers judged between 79 (71%, Engineer B) and 109 (97%, Engineer C) as real, and between 0 and 13 as not real. By majority, 104 of the 112 verified findings (93%) are real; all five engineers judged 75 of them real, and a majority rejected none. The eight findings without a majority were split between real, not real and unsure answers, and most of them come from one document.

Pairs of engineers gave the same answer on 82% of the verified findings. Fleiss' kappa is nonetheless low ($\kappa = 0.17$), as nearly all answers are real and little variation remains for kappa to measure, whereas Gwet's AC1 is 0.80, at the upper end of substantial agreement [39,40]. Overall, across 292 items, the engineers judged 82% as real by majority; AC1 is 0.74, and $\kappa$ is 0.40. The items that did not enter verification were judged real less often. By majority, 83 of the 112 Medium findings (74%) and 21 of the 29 figure items (72%) are real, and a majority rejected 23 Medium findings and 5 figure items, compared with none of the verified findings. The difference is consistent with verification adding precision, although the groups also differ in severity and type.

On severity, the most frequent grade among the engineers who judged a finding real matches the verification grade for 88 of the 104 findings judged real by majority, with three ties resolved toward the verification grade. Of 37 Critical findings, 34 remain Critical. Of 67 High findings, 54 remain High, 2 are raised to Critical, and 11 are lowered to Medium. Therefore, the count of High findings in Section 4.4 is an upper value, and the count of Critical findings is supported.

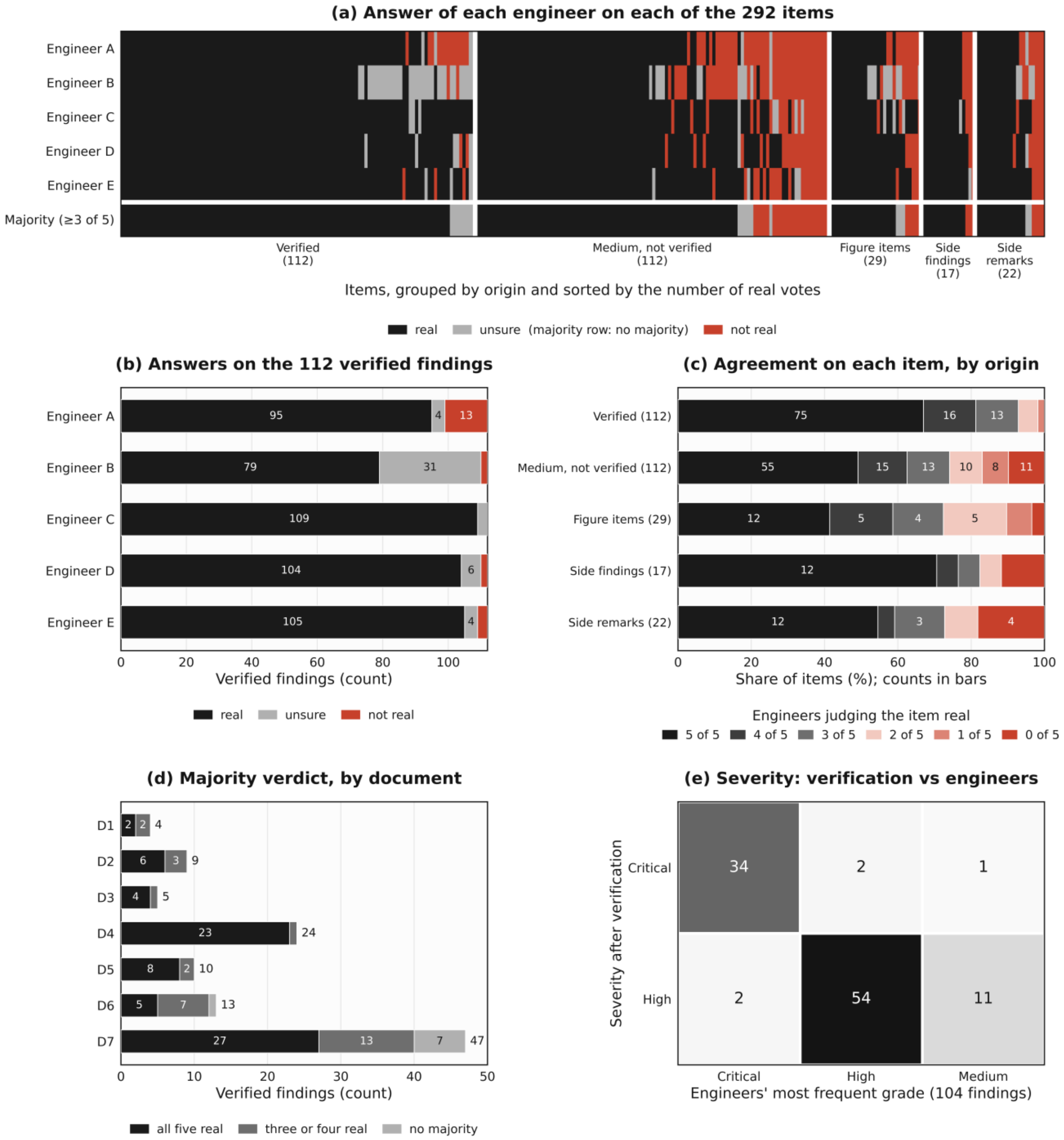

Fig. 5 Blind adjudication of the findings by five practicing engineers

## *4.4 Distribution by type, document and location*

Figure 6a shows that cross-reference errors are the most frequent type (25 of 112 findings), followed by parallel text (18), units and notation (16), table-internal (14), equation versus table or figure (13), scope and applicability (9), figure versus clause (9), and definition and symbol (8). The three types that can be found only by reading tables, figures and equations account for 36 findings (32%). By nature, 42 findings are numerical, 37 editorial and 33 logical. By severity, 39 are Critical (24 unconservative), and 73 are High.

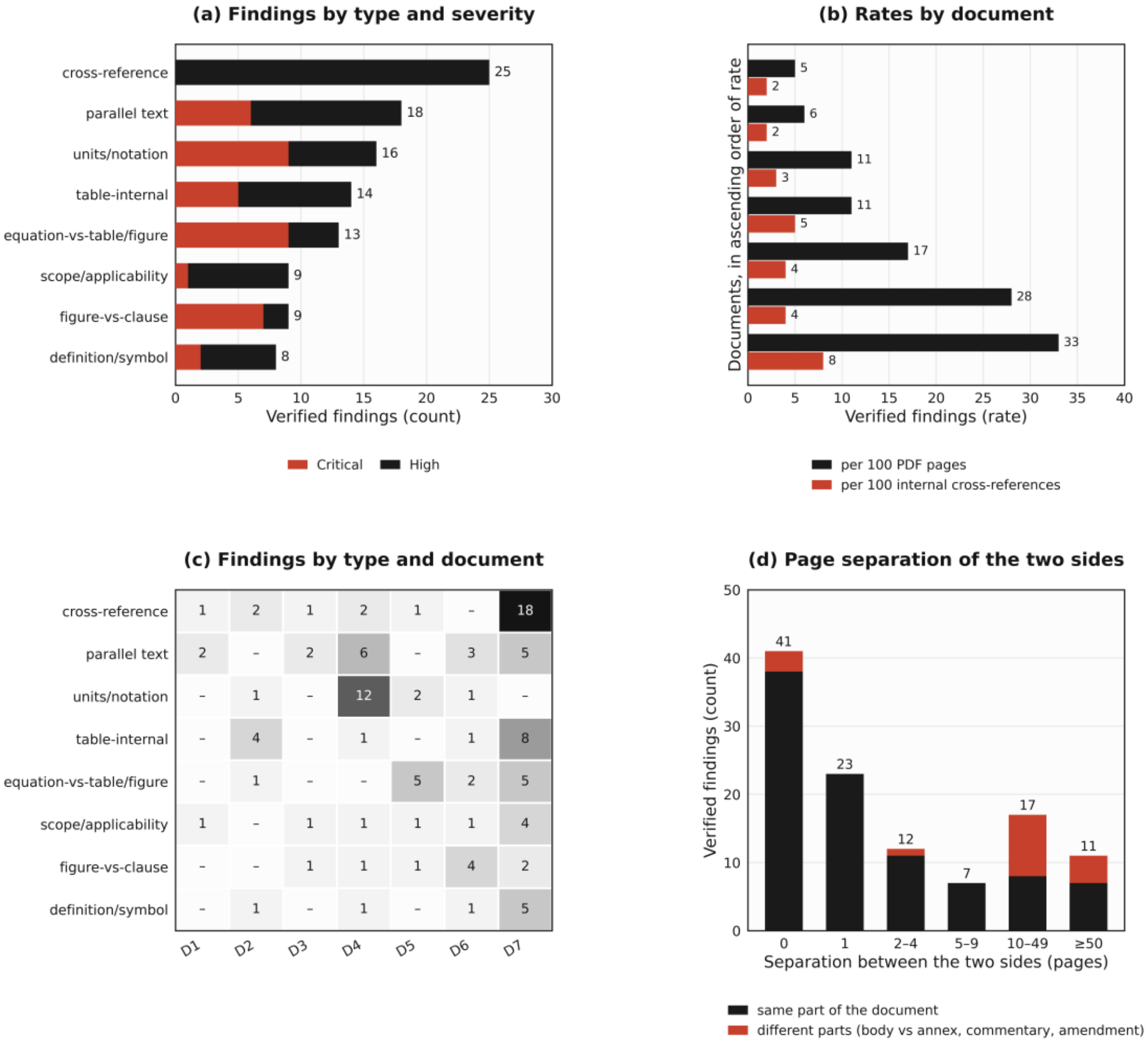

Fig. 6 Distribution of the verified findings, showing (a) the number of findings of each type, divided by severity after verification, (b) the rate of findings per 100 PDF pages and per 100 internal cross-references for the seven documents, in ascending order, (c) the number of findings of each type in each document, where a dash marks zero, and (d) the page separation between the two sides of each finding, divided by whether both sides lie in the same part of the document.

All seven documents contain verified findings, and the per-page rate varies severalfold across the set (see Fig. 6b). When expressed per 100 PDF pages, the rate ranges from 5.1 to 32.9, with a representative weighted average of 13.6 for the seven documents combined. Expressed per 100 internal cross-references, which corrects for density, the rate is 3.6 for the set and also varies severalfold between documents. The type mix also differs by document, as noted in Fig. 6c. In one document, units and notation account for half of the findings. In another, cross-references account for more than one-third of the findings; in a third, equation-versus-table-or-figure findings account for half. With one or two documents per publisher, these differences describe the documents and do not support comparisons between organizations.

To further examine our results, Fig. 6d shows the separation between the two sides for each finding. The same figure shows the median separation is one page, and 37% of findings have both sides on the same page. This means that many of these inconsistencies are local and could be caught by a reader of one page who checks the note, footnote or where-list against the clause it serves. Still, the distribution has a long tail, and 28 findings are separated by 10 pages or more, with the largest separation reaching nearly 200 pages. Seventeen findings have two sides in different parts of the document (body, annex, appendix, commentary or amendment). Such findings are the ones that a review organized by chapter or by part is least likely to catch.

### *4.5 Consequence of the findings*

Our results identify 40 findings that change a computed quantity by an amount that can be expressed as a percentage (Fig. 7). Their median difference is 15%, and 16 of the 40 are below 10%. Several of the largest differences are severalfold and arise either when a constant is printed on the wrong unit basis, or when one symbol carries two meanings. For example, in one document, the two readings of such a symbol differ severalfold. The difference is expressed relative to the smaller of the two results, so that a factor of two reads as 100% in either direction.

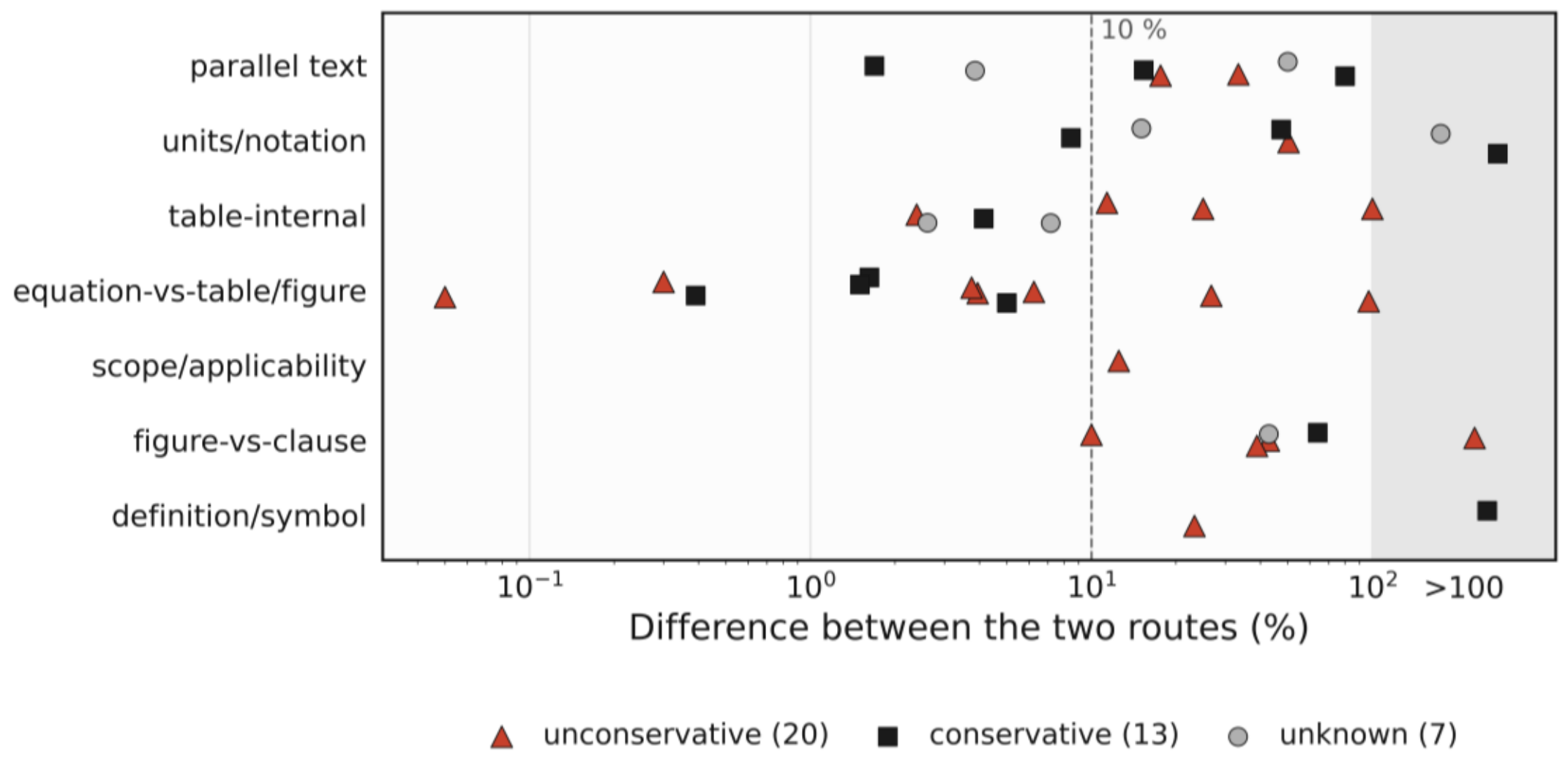

Fig. 7 Size and direction of the numerical differences between the two routes

### *4.6 Cost*

The run logged about 10.7 million tokens for the audit, verification, and reporting agents, or about 1.3 million tokens per 100 PDF pages. Verification accounted for about 7.1 million of these tokens.

## 5. Discussion

Here, we discuss what the findings imply for standards development, where the procedure fits in the life of a standard, its limitations, and the research it calls for.

### *5.1 Inconsistency as a property of revised documents*

The seven selected documents differ in publisher, country, material, purpose, and age, yet all contain verified internal inconsistencies of the same kind. The pattern in Section 4.4 is consistent with an origin in the revision process. This may include copied lists revised in one place, renumbered figures still cited by their old numbers, and unit conversions added to one side of a dual-unit document, all of which are failures at the boundary between two pieces of text maintained separately. Take the case of one document, in which the text introduced by a later revision uses a symbol already defined elsewhere in the document. The revision is complete on its own terms, and the inconsistency appears in combination with the earlier definition that the revision left unchanged.

One could argue that most such findings are editorial and that users could resolve them from context without harm. However, editorial findings are the second-largest group by nature (37 of 112), and 39 findings are Critical; 24 of these yield results on the unconservative side when the document is followed as printed. Further, editorial slips in cross-references become consequential when the clause they point to prescribes a different value, and the user who follows such a reference cannot tell that it is wrong. This reading suggests that the rate of inconsistency in a building code or standard depends as much on its density of internal dependencies and on how often it has been revised as on its length. Simply, a standard accumulates inconsistencies at the boundaries between parts maintained separately, and a review organized by chapter or by task group follows the same boundaries.

## *5.2 Guidance for committees*

The classes of taxonomy presented in Section 3.4 can be translated into checks that a committee can run before a ballot, with or without agents. For example, internal citations can be resolved against an inventory of clauses, tables, figures, and equations at little cost. Lists that appear in more than one place can be compared word by word. Tables that a clause says are generated by an equation can be regenerated from that equation, and dual unit values can be converted and compared. The long tail of separations, with 28 findings ten or more pages apart, and the findings that cross the boundary between the body and the annex or commentary are the ones that call for a full document check after each revision. Committees can also act on the severity scale, wherein critical findings, in which two routes in the same document give results that differ unconservatively or by at least 10%, warrant errata. High findings, in which a clause cannot be executed as printed, warrant a correction in the next edition and, where the ambiguity affects design, an interpretation. The plain-language entries produced by the procedure are written for this purpose.

## *5.3 When and where to use the agents*

The procedure can be applied at several points in the life of a building code or a standard. More specifically, if the procedure is used during the drafting phase, a task group can run the layers and the parallel list layer on its own chapter whenever it revises it, to catch errors before they leave the group. In a later phase, before a ballot or a public comment period, a full audit of the draft provides the committee with a list of candidate inconsistencies to resolve before reviewers see them. After publication, the procedure can triage user reports by checking whether a reported discrepancy is internal and whether related clauses share it, and it can check a new erratum for consequences elsewhere in the document.

In reality, the organization that owns a draft is also the one best placed to run the procedure on hardware it controls. The interface in Section 3.1 is designed to allow this, with the same task specifications and output schema regardless of whether the models are accessed as a service or run locally. The trade-off concerns the size of the LLM that an organization can host. When using smaller models that retain less context, deployments on such hardware may need to stage one claim at a time, using only the pages it cites rather than the entire claims file.

## *5.4 Limitations*

The proposed procedure checks the internal consistency of a standard and does not judge its technical correctness. As a result, a standard can pass the audit and still contain technically incorrect provisions, for example, when a table and the equation that generates it are based on the same incorrect material property. Conversely, a standard whose provisions are technically sound can fail the audit when one of them cites the wrong clause.

In the architecture used, the verified findings depend on agreement between two agents from a single developer (though the procedure could accommodate multiple developers and agents), introducing the risk of shared errors. The control claims described in Section 3.6 verify that a verifier reads the cited page, and the engineers' adjudication remains the sole check on errors that both agents could make on the same page. Hence, it may be worth exploring the use of verifiers from different developers to possibly further reduce this risk. The inconsistencies the audit misses lack an equivalent external check and are estimated by recalling the procedure, which is the weakest aspect of this study. Recall could be measured on a single document, as errata for the audited editions of the other six documents could not be located or are already printed in the audited copies. Of a small number of published corrections to that document, the audit recovered one, and it also reported findings that the errata do not list. Thus, the procedure finds inconsistencies that have not been reported, while the share of all inconsistencies that it finds remains unknown.

The errata of the seven documents are also relevant to the argument that the agents had seen published corrections in training and reproduced them as findings. Of the 112 verified findings, one matches a published erratum to the audited edition. As mentioned earlier, the corrections to the other six documents either could not be located or are already printed in the audited copies. Thus, the remaining 111 findings lack a published correction that the models could have recalled. In addition, each of these findings was confirmed against the printed page by the verifiers and judged by the engineers. The documents used in this study were all in English, and the procedure has yet to be tested on documents in other languages or on bilingual editions.

## *5.5 Future research directions*

The first direction that follows from these limitations is to optimize the choice of agent per task. This is because the layers differ in what they ask of a model, from resolving citations against an inventory to back-solving a table from an equation. Therefore, matching each layer to the smallest model that performs it reliably would reduce costs and enable local deployment on more modest hardware. Such matching calls for a benchmark of standards pages with known inconsistencies, which this study's findings can seed.

Another direction is to include committee members in the loop, since such members hold the codal intent behind the provisions, and a procedure in which agents propose findings and members accept, reject or reclassify them would make the adjudication of Section 3.7 part of the committee's workflow. In this direction, the members' decisions, once recorded, would also provide the labeled data needed to measure and improve precision by class.

Proposing corrections, as opposed to detecting inconsistencies, is a further direction, since detection and verification establish that two statements in a standard disagree and leave open which of the two the committee intended. One takes a second look at the findings of Section 4 to realize that they fall into three groups based on how far the document itself settles the correction. In the first, the correction follows from the page, as in an arithmetic slip, a unit conversion, a citation with one possible target, or a missing parenthesis. In the second, the correction depends on the provenance of a value, namely, the background paper, test series or earlier edition from which it was taken. In the third, both statements are defensible, and the choice is a matter of engineering judgment, as in a scope where two clauses define it differently.

So, future studies could explore how agents can propose corrections in the first two groups, provided that the proposal cites the page or source that fixes it and states when no source was found. For the third group, an agent can set out the options and the numerical consequence of each, and the decision rests with the committee, which holds the intent behind the provisions. This boundary follows from Section 5.4, as a proposal in the second or third group is a judgment of technical correctness that the procedure does not make. The corrected text can be audited again on the clauses it touches to confirm that the correction introduces no new inconsistencies, and a worked example computed by both routes can confirm that a Critical finding is resolved. In this direction, published errata can serve as a reference where they exist, and committee members can accept, revise or reject each correction, which would also supply the labelled data needed to measure precision by class.

## 6. Conclusions

The audit reported in this paper indicates that flaws and internal inconsistencies are seen to occur in several building codes and standards. These issues span provisions that cannot be executed as written, as well as alternative routes to the same quantity that return different values. At present, such inconsistencies are handled through errata programs, which list only the cases that readers report to the publisher. This means that, at a minimum, the remainder has not been measured.

To measure this remainder, we propose a procedure in which AI agents audit the full content of a codal document, including its tables and equations, for internal inconsistencies. Each finding is then verified blind against planted controls before it is reported, along with its clause location and quoted text. However, a finding that passes this verification is not necessarily indicative of an inconsistency in a design engineer's view. To examine this point, practicing engineers judged 93% of the verified findings real (by majority vote). Our study notes that it is possible to successfully verify the internal consistency of a building code or standard. Such a measurement creates a need for professional bodies to check codal internal consistency during drafting (prior to publication).

The proposed procedure is independent of the AI agent and, as in this study, can run on hardware controlled by the standards body, allowing drafts that cannot leave the organization to be audited internally. In parallel, the research community needs to measure how reliably such audits perform across AI agents and languages. The same measurement is needed for document types beyond code/standards before the procedure is applied to them.

Additional principal findings include:

- The examined codes/standards from five publishers in three jurisdictions contain verified internal inconsistencies. The 112 verified findings amount to 13.6 per 100 PDF pages overall, and to 3.6 per 100 internal cross-references.
- Of the 112 verified findings, 39 are Critical, in that following the document as printed gives a result that differs from another route in the same document unconservatively or by at least 10%, and 24 of these are unconservative. The remaining 73 are High, either because clauses cannot be executed as printed or because of conservative differences.
- Cross-reference errors are the most frequent type of inconsistency, followed by parallel-text conflicts and errors in units and notation.
- Three types of inconsistency appear only in tables, figures, or equations, and together account for 32% of the examined sample. Therefore, a check limited to the extracted text of a document is likely to miss about one-third of the findings.

## Data availability

The aggregated data are available from the corresponding author upon request.

## Conflict of interest

The author declares no conflict of interest.